\documentclass[11pt]{article}

\usepackage[preprint]{acl}

\usepackage{times}
\usepackage{latexsym}

\usepackage[T1]{fontenc}

\usepackage[utf8]{inputenc}

\usepackage{microtype}

\usepackage{inconsolata}

\usepackage{graphicx}

\usepackage{amsmath,amssymb}
\usepackage{booktabs,multirow,array,tabularx}
\newcolumntype{Y}{>{\raggedright\arraybackslash}X}
\usepackage{enumitem}   

\newcommand{\ff}{\textsc{FinCompute}}
\newcommand{\fone}{macro-F1}

\title{Where Should a Financial Language Model Spend Its Compute?}

\author{
  \textbf{Ojas Nimase\textsuperscript{1}}\quad
  \textbf{Xinyan Xie\textsuperscript{1}}\quad
  \textbf{Yue Zhao\textsuperscript{1}}\quad
  \textbf{Yushun Dong\textsuperscript{2}}
\\
  \textsuperscript{1}University of Southern California\quad
  \textsuperscript{2}Florida State University
\\
  \texttt{\{nimase, xinyanx, yzhao010\}@usc.edu}\quad
  \texttt{yd24f@fsu.edu}
}

\begin{document}
\maketitle
\begin{abstract}
Large language models (LLMs) are increasingly deployed to classify financial text. Two method types adapt an LLM to this task: prompting, which optimizes the query, and fine-tuning, which updates the model's weights on labeled data. Practitioners choose between them, yet most methods were evaluated on their own model, data, and metric, without reported cost. We present \ff{}, a benchmark that re-implements twelve financial sentiment methods on one corpus. It measures accuracy alongside per-query and training cost while varying the model (family, size, precision) and its adaptation (training data, data size, prompting effort). We report three findings. First, neither a larger model nor heavier prompting substitutes for fine-tuning: a smaller fine-tuned model beats a larger prompted one at a fraction of the per-query cost. Second, the gap lies at the neutral boundary: most errors confuse neutral with positive or negative rather than positive with negative, and prompted models misjudge both how many sentences are neutral and which ones. Third, fine-tuning gains carry over to text similar to the training data but not to different text (news, but not tweets), so a new kind of text needs its own labels. The full implementation is available: \url{https://github.com/LabRAI/Financial-AI-Benchmarking}.
\end{abstract}

\section{Introduction}
\begin{figure}[t]
    \centering
    \includegraphics[width=\columnwidth]{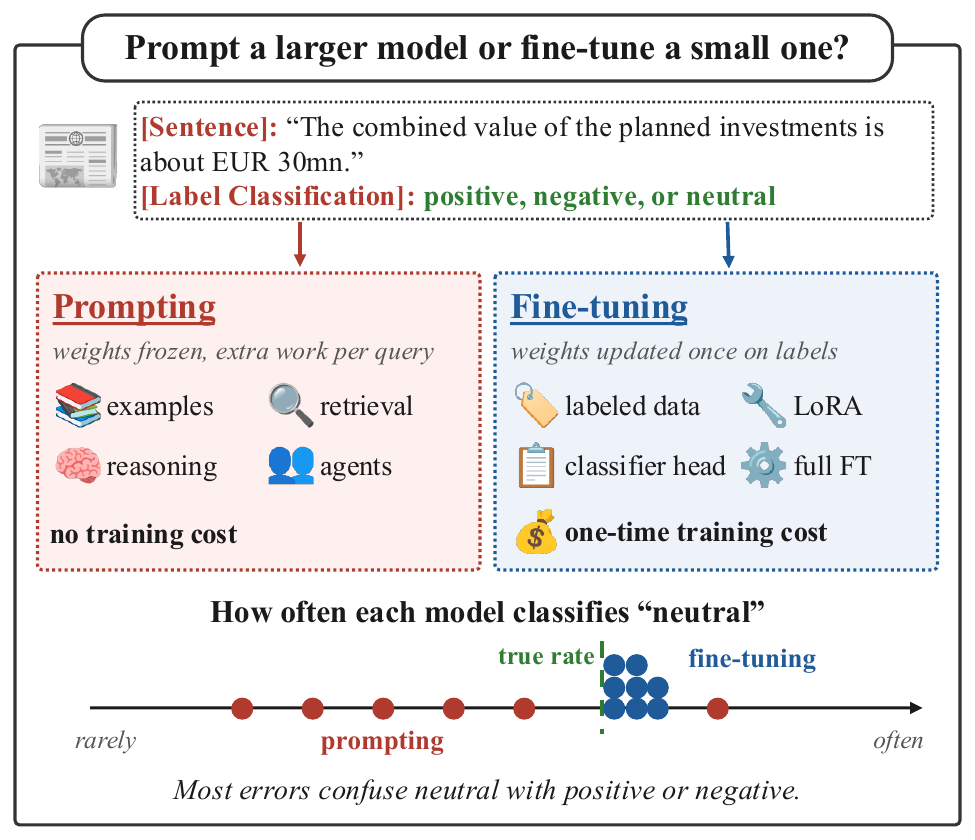}
    \caption{Prompting versus fine-tuning for financial sentiment analysis.}
    \label{fig:teaser}
\end{figure}

Large language models (LLMs) have emerged as powerful tools for processing the vast amounts of unstructured text generated by financial markets. LLM-based sentiment signals now feed trading, research, and surveillance systems across the financial value chain~\citep{wu2023bloomberggptlargelanguagemodel,xie2024finbenholisticfinancialbenchmark}. However, this is under a constraint most NLP settings lack: the time and money spent answering each query are charged against a strategy's returns~\citep{cartea2019latencyliquidityrisk} so a model that performs well in the laboratory can be unusable in production~\citep{tavasoli2025responsibleinnovationstrategicframework}. Every published method for adapting an LLM to financial text falls into one of two families. Prompting methods leave the model's weights unchanged and improve its answers by adding demonstrations, retrieved context, multi-step reasoning, or multiple cooperating agents to each query~\citep{wei2025largelanguagemodelsgood,zhang2023enhancingfinancialsentimentanalysis,deng2022llmsknowfinancialmarkets,10.1145/3688399}. Fine-tuning methods instead update the model's weights once on labeled data through low-rank adapters, classification heads, or full fine-tuning~\citep{liu2023fingptdemocratizinginternetscaledata,10.1145/3677052.3698696,luo2024pretrainedlargelanguagemodels,aparicio2024biofinbertfinetuninglargelanguage} (Figure~\ref{fig:teaser}).

The prevailing intuition, borrowed from reasoning benchmarks, is that scale and inference-time effort can substitute for labels: a larger model with more demonstrations, reasoning paths, or agents should approach a fine-tuned smaller one~\citep{snell2024scalingllmtesttimecompute,brown2024largelanguagemonkeysscaling,agarwal2024manyshotincontextlearning}. The evidence for or against this in finance was never collected under comparable conditions. The twelve methods we benchmark were reported on base models ranging from BERT to GPT-4, on different combinations of datasets, and with different headline metrics, and only methods from the same authors share a setup. Existing financial benchmarks do not settle the question. They rank individual models rather than the families of adaptation method a practitioner chooses between~\citep{NEURIPS2023_6a386d70,xie2024finbenholisticfinancialbenchmark,tang2025finmtebfinancemassivetext,matlin-etal-2025-financial}. They don't hold base model or the training data fixed across the methods they compare so a measured gap between two methods confounds the method with the model and data that carried it~\citep{NEURIPS2023_6a386d70,xie2024finbenholisticfinancialbenchmark,tang2025finmtebfinancemassivetext,matlin-etal-2025-financial}. They also report task accuracy far more than the actual costs that decide whether a method is deployable, leaving the accuracy--cost trade-off this paper isolates unmeasured~\citep{NEURIPS2023_6a386d70,xie2024finbenholisticfinancialbenchmark,tang2025finmtebfinancemassivetext}.

As a result, we identify three gaps that keep the practitioner's question open. \emph{Confounded Comparisons}: because the base model and dataset change across almost every published method, a difference between two published numbers cannot be attributed to the method. \emph{Uncounted Cost}: prompting methods require an incremental cost on every query while fine-tuning methods have a one-time training cost and no financial benchmark reports training cost, let alone both costs on one scale. \emph{Limited Diagnostic Insight}: existing benchmarks report aggregate scores that establish which method ranks higher but not the mechanism behind the gap, offering little basis to predict whether such results persist under a change of base model, scale, or evaluation distribution.

To address these gaps, we present \textbf{\ff}. Its scope is how to adapt a shared LLM base model for sentence-level financial sentiment classification. Each method enters as an adapted configuration that keeps its adaptation mechanism on the shared model, not as a full reproduction of the original system. To handle \emph{Confounded Comparisons}, we unify five public sentiment datasets used across the benchmarked methods into a single corpus with one record format and evaluate every method on it (Section~\ref{sec:data}). To handle \emph{Uncounted Cost}, we run all methods under one protocol and measure both the per-query cost and the one-time training cost of each (Section~\ref{sec:protocol}). To handle \emph{Limited Diagnostic Insight}, we vary one design axis at a time and trace every accuracy difference to the per-example predictions that produced it (Section~\ref{sec:experiments}). The contributions of this paper are:
\begin{itemize}[leftmargin=*,topsep=2pt,itemsep=1pt]
   \item \textbf{Controlled Corpus and Protocol}: A unified financial sentiment corpus from five public sources on which every method is run under identical conditions (same base model, data, and hardware) so performance differences reflect the method rather than the setup.
    \item \textbf{Cost Accounting}: Per-query cost and one-time training cost for every method on one scale including the query volume at which fine-tuning's upfront cost is repaid.
    \item \textbf{Diagnostic Analysis}: An analysis that traces each accuracy gap to error types, predicted label rates, and held-out sources, with calibration controls and paired confidence intervals, so a practitioner can find the best method.
\end{itemize}
Our experiments yield three findings. First, smaller fine-tuned models beat larger prompted ones at a fraction of the per-query cost, and in the configurations we test neither a larger model, more prompting, nor calibrating the prompt closes the gap. Second, most errors confuse neutral with positive or negative. Prompted models misjudge both how many sentences are neutral and which ones, while fine-tuned models predict neutral at about the rate in their training data. Third, on the five sources we test, fine-tuning gains carried over to held-out news but not to held-out tweets, microblog posts, or biotech news.

\section{Related Work}
\label{sec:related}

\begin{figure*}[t]
    \centering
    \includegraphics[width=\textwidth]{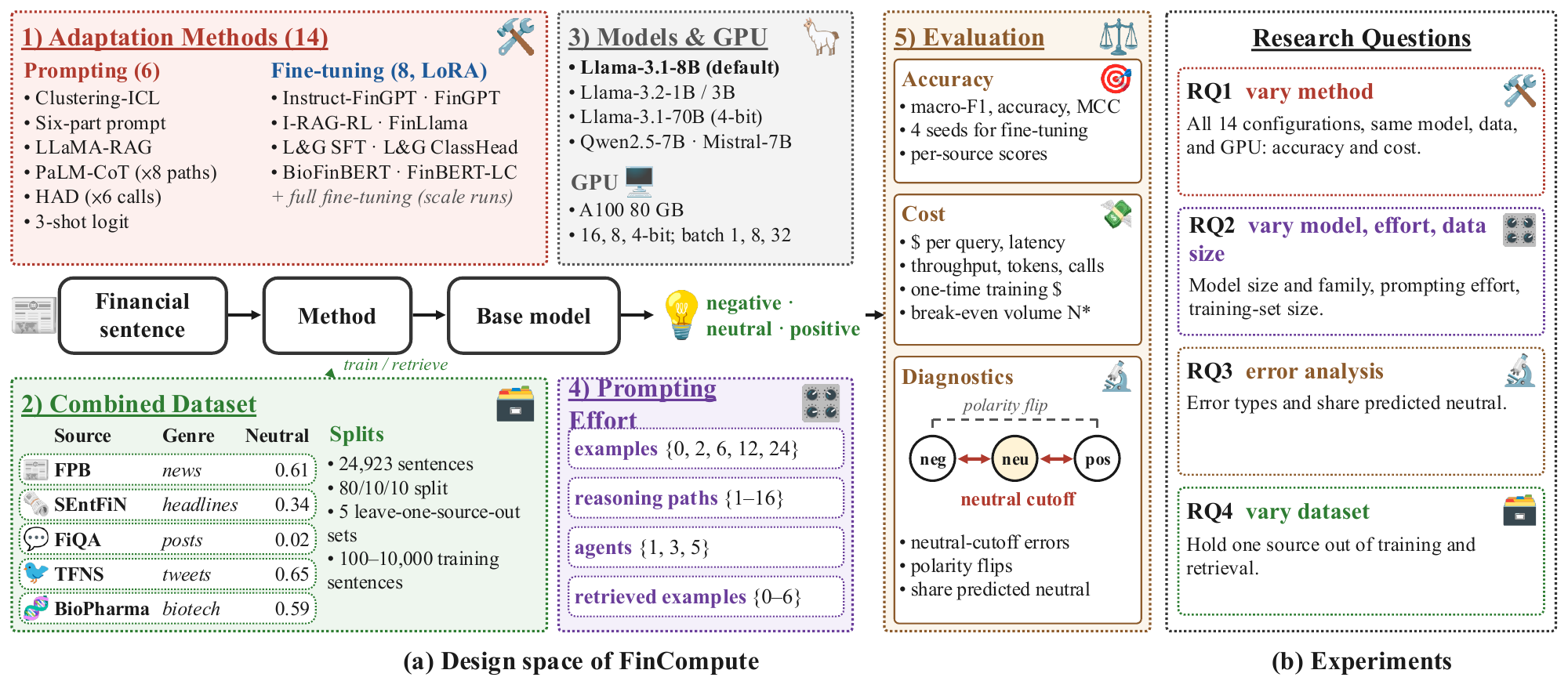}
    \caption{(a) The design space of \ff{}: \textcolor[HTML]{B03A2E}{1) adaptation methods}, \textcolor[HTML]{2E7D32}{2) the combined dataset}, \textcolor[HTML]{555555}{3) models and GPU}, \textcolor[HTML]{6A3D9A}{4) prompting effort}, and \textcolor[HTML]{8C5A2B}{5) evaluation}. (b) The four research questions.}
    \label{fig:overview}
\end{figure*}

\paragraph{LLMs for financial sentiment analysis.}
Financial sentiment analysis (FSA) labels a sentence about a company, market, or asset as negative, neutral, or positive. Prompting methods select demonstrations, add retrieved context, reason step by step, or use several agents~\citep{wei2025largelanguagemodelsgood,10605292,10473283,zhang2023enhancingfinancialsentimentanalysis,deng2022llmsknowfinancialmarkets,10.1145/3688399}. Fine-tuning methods train adapters or classification heads on labeled sentences~\citep{zhang2023instructfingptfinancialsentimentanalysis,liu2023fingptdemocratizinginternetscaledata,zhao2024aligningllmshumaninstructions,10.1145/3677052.3698696,luo2024pretrainedlargelanguagemodels,aparicio2024biofinbertfinetuninglargelanguage,atsiwo2024financialsentimentanalysisleveraging}. Most methods were tested with their own base model, data, and metric (Table~\ref{tab:settings}), and surveys group these methods without comparing them experimentally~\citep{10.1145/3604237.3626869,nie2024surveylargelanguagemodels,tatarinov2025languagemodelingfuturefinance}. The closest studies find that fine-tuning beats few-shot prompting of the same small models~\citep{10.1145/3706119} and that large prompted models err mostly on neutral sentences~\citep{wei2025largelanguagemodelsgood}. Neither compares published methods on one base model, measures cost, or tests held-out sources.
\paragraph{Financial benchmarks.}
Financial benchmarks evaluate models on many tasks and rank them~\citep{NEURIPS2023_6a386d70,xie2024finbenholisticfinancialbenchmark,tang2025finmtebfinancemassivetext,matlin-etal-2025-financial}. They compare models rather than adaptation methods, and none of them keeps the base model fixed across methods or reports training cost. Our design is closer to controlled benchmarks in other areas, which first list the settings used by prior work and then re-run every method under one shared setup~\citep{10.1145/3770855.3817524}.

\paragraph{Scale, inference-time compute, and demonstrations.}
On reasoning tasks, using more computation at inference time can match the gains of a larger model~\citep{snell2024scalingllmtesttimecompute,brown2024largelanguagemonkeysscaling}, and adding hundreds of demonstrations to the prompt keeps improving results on many tasks~\citep{agarwal2024manyshotincontextlearning}. Other work shows that demonstrations often help mainly by showing the model the possible labels and the answer format, rather than by teaching it how inputs map to labels~\citep{min-etal-2022-rethinking}. Prompted models also tend to favor some labels, which calibration can partly correct~\citep{zhao2021calibrateuseimprovingfewshot,fei-etal-2023-mitigating}, and fine-tuning and in-context learning should be compared on the same model and number of examples~\citep{mosbach-etal-2023-shot}. Following inference benchmarks, we report latency, throughput, and cost~\citep{reddi2020mlperfinferencebenchmark,pope2022efficientlyscalingtransformerinference,kwon2023efficientmemorymanagementlarge}, and we test lower-precision weights following work on quantization~\citep{dettmers2022llmint88bitmatrixmultiplication,dettmers2023qloraefficientfinetuningquantized}.
\paragraph{Distribution shift and contamination.}
Pretrained models lose accuracy when the test text differs from the training text~\citep{hendrycks-etal-2020-pretrained,gururangan-etal-2020-dont,ramponi-plank-2020-neural}, and benchmark scores can be inflated when test sets leak into pretraining data~\citep{sainz-etal-2023-nlp} which methods such as Min-K\% Prob try to detect~\citep{shi2024detectingpretrainingdatalarge}. In Section~\ref{sec:rq4}, we check whether either one explains where the gains from fine-tuning carry over to new datasets.

\section{Benchmark Design}
\label{sec:design}
Each run in \ff{} depends on four choices: the adaptation method, the base model, the data (training set, retrieval pool, and test set), and the hardware (GPU, weight precision, and batch size). Prior work tested most methods with their own base model, data, and metric (Table~\ref{tab:settings}). We run every method with the same default model, data, and hardware, and then change one of these at a time (Figure~\ref{fig:overview}a).

\begin{table*}[t]
  \centering
  \renewcommand{\arraystretch}{1.05}
  \setlength{\tabcolsep}{3pt}
  \scriptsize
  \begin{tabularx}{\textwidth}{@{}>{\hsize=1.35\hsize}Y|c|>{\hsize=0.85\hsize}Y|>{\hsize=1.05\hsize}Y|>{\hsize=0.75\hsize}Y@{}}
    \toprule
    \textbf{Method} & \textbf{Family} & \textbf{Original base} & \textbf{Original data} & \textbf{Original metric} \\
    \midrule
    Clustering-ICL~\citep{wei2025largelanguagemodelsgood}            & prompt & GPT, Gemini, Claude, Llama, DeepSeek & FiQA, TFNS               & accuracy \\
    Six-part prompt~\citep{10605292}       & prompt & GPT-4, GPT-3.5, PaLM-2  & FPB, TFNS                         & accuracy, F1 \\
    LLaMA-RAG~\citep{zhang2023enhancingfinancialsentimentanalysis}           & prompt & LLaMA-7B                & FPB, TFNS, FiQA                   & accuracy, F1 \\
    PaLM-CoT~\citep{deng2022llmsknowfinancialmarkets}                  & prompt & PaLM                    & Reddit, FiQA news, FiQA posts     & accuracy \\
    HAD~\citep{10.1145/3688399}                  & prompt & GPT-3.5, BLOOMZ-560m    & FPB, StockSen, CMC, FiQA, SEntFiN & accuracy, F1 \\
    3-shot logit~\citep{luo2024pretrainedlargelanguagemodels}                & prompt & Llama-2-7B              & FPB                               & accuracy \\
    \midrule
    Instruct-FinGPT~\citep{zhang2023instructfingptfinancialsentimentanalysis}      & tune & LLaMA-7B                & FPB, TFNS, FiQA                   & accuracy, F1 \\
    FinGPT~\citep{liu2023fingptdemocratizinginternetscaledata}              & tune & Llama-2, ChatGLM2, GPT-3.5 & FPB, FiQA, TFNS, NWGI          & F1, accuracy, return \\
    I-RAG-RL~\citep{zhao2024aligningllmshumaninstructions}              & tune & LLaMA-2 (7B--70B)       & FPB, TFNS, FiQA                   & accuracy, F1, Sharpe \\
    FinLlama~\citep{10.1145/3677052.3698696}         & tune & Llama-2-7B              & FPB, FiQA, TFNS, GPT-labeled      & Sharpe, return \\
    L\&G SFT / ClassHead~\citep{luo2024pretrainedlargelanguagemodels}     & tune & Llama-2-7B              & FPB                               & accuracy \\
    BioFinBERT~\citep{aparicio2024biofinbertfinetuninglargelanguage}      & tune & BioBERT                 & BioPharma-Dive, FPB, FiQA         & accuracy, F1 \\
    FinBERT-LC~\citep{atsiwo2024financialsentimentanalysisleveraging}         & tune & BERT                    & FPB, synthetic                    & accuracy, F1 \\
    \midrule
    \textbf{\ff} (fourteen adapted configurations) & both & Llama-3.1-8B; Qwen2.5-7B; Mistral-7B & combined dataset (Table~\ref{tab:sources}) & \fone, MCC, \$/query, ms, tokens \\
    \bottomrule
  \end{tabularx}
  \caption{The original setup of each method, compared with the single setup in \ff{}. FPB = Financial PhraseBank; TFNS = Twitter Financial News Sentiment; NWGI = News With GPT Instruction.}
  \label{tab:settings}
\end{table*}

\subsection{Methods}
\label{sec:methods}
This study compares adaptation families under one protocol. It does not reproduce each published system. We adapt twelve published FSA methods to a shared base model and shared data. Each adapted configuration keeps the method's adaptation mechanism and drops the parts that need a different base model or data the other methods lack (listed at the end of this section), and we mark every method as an adapted configuration in our tables. One paper~\citep{luo2024pretrainedlargelanguagemodels} contributes three variants, so we evaluate fourteen configurations in total (Table~\ref{tab:settings}; training settings in Appendix~\ref{app:methods}). We group them in two ways. Their \emph{family} is either prompting, which keeps the model's weights unchanged and does extra work for each query, or fine-tuning, which updates the weights once using labeled data. Their \emph{output type} is how they get a label from the model. A method can generate the label as a word, read the model's scores for the three label words in a single forward pass, or use a classification head.

Six configurations use prompting. Clustering-ICL picks six demonstrations, two per class, by clustering sentence embeddings~\citep{wei2025largelanguagemodelsgood,reimers-gurevych-2019-sentence}. The six-part prompt asks the model to consider six financial aspects of the sentence before it answers~\citep{10605292}. LLaMA-RAG adds up to five similar unlabeled passages retrieved from the training data. The original also fine-tunes the model on financial sentiment instructions and retrieves external news~\citep{zhang2023enhancingfinancialsentimentanalysis}. We keep only retrieval so that it tests retrieval without training since I-RAG-RL already combines instruction tuning with retrieval. PaLM-CoT asks the model to reason, samples eight answers, and takes a majority vote~\citep{deng2022llmsknowfinancialmarkets,wang2023selfconsistency}. HAD has five specialist agents and one summarizing agent discuss each sentence, taking six model calls per query~\citep{10.1145/3688399}. The three-shot logit baseline shows the model three labeled examples and reads the label from its scores~\citep{luo2024pretrainedlargelanguagemodels}.

The other eight configurations use fine-tuning, all with low-rank adaptation (LoRA), which trains a small number of new weights and keeps the original weights frozen~\citep{hu2022lora,peft}. Instruct-FinGPT~\citep{zhang2023instructfingptfinancialsentimentanalysis}, FinGPT~\citep{liu2023fingptdemocratizinginternetscaledata,dettmers2023qloraefficientfinetuningquantized}, which loads the base model in 4-bit precision, and I-RAG-RL~\citep{zhao2024aligningllmshumaninstructions}, which adds three retrieved labeled examples to the prompt, all generate the label as a word. L\&G SFT reads the label from the model's scores. FinLlama, L\&G ClassHead, BioFinBERT, and FinBERT-LC use a classification head, and FinBERT-LC also adds 2{,}000 examples per label, each made by joining two training sentences with the same label~\citep{10.1145/3677052.3698696,luo2024pretrainedlargelanguagemodels,aparicio2024biofinbertfinetuninglargelanguage,atsiwo2024financialsentimentanalysisleveraging}. To keep every configuration on the same base model and training data, we leave out three parts of the original methods. These removals concern the methods only and do not change the combined dataset or the shared fine-tuning code. We drop the domain-specific pretraining of BioFinBERT and FinBERT-LC because it needs a different base model, the GPT-generated sentences of FinBERT-LC because they add data the other methods lack, and the stock-price feedback used by FinGPT and I-RAG-RL because our sentiment data has no prices. For the experiments on model size, we also train two configurations with full fine-tuning, which updates all of the model's weights.

\subsection{Combined Dataset}
\label{sec:data}
Sentence-level FSA is the one task that all twelve methods support, so we build a single dataset for it from five public sources (Table~\ref{tab:sources}). Financial PhraseBank (FPB) has sentences from financial news labeled by finance experts~\citep{10.1002/asi.23062}. FiQA-2018 has microblog posts and headlines with a continuous sentiment score, which we turn into a label using its sign~\citep{10.1145/3184558.3192301}. TFNS has financial tweets.\footnote{\url{https://huggingface.co/datasets/zeroshot/twitter-financial-news-sentiment}} SEntFiN~1.0 has news headlines, and we keep only the ones that mention a single company~\citep{https://doi.org/10.1002/asi.24634}. BioPharma-Dive has sentences from biotech news released with BioFinBERT, and about 40\% of them were labeled by a language model instead of a person~\citep{aparicio2024biofinbertfinetuninglargelanguage}. The release does not mark which sentences a model labeled, so the two label types cannot be scored separately.

\begin{table}[t]
\centering
\small
\setlength{\tabcolsep}{2.5pt}
\begin{tabular}{@{}llrrrr@{}}
\toprule
\textbf{Source} & \textbf{Genre} & \textbf{Year} & \textbf{Sentences} & \textbf{Test} & \textbf{Neutral} \\
\midrule
FPB & news & 2014 & 2{,}259 & 228 & 0.61 \\
SEntFiN & headlines & 2022 & 7{,}841 & 786 & 0.34 \\
FiQA & posts & 2018 & 1{,}110 & 114 & 0.02 \\
TFNS & tweets & 2022 & 11{,}893 & 1{,}191 & 0.65 \\
BioPharma & biotech & 2024 & 1{,}820 & 184 & 0.59 \\
\midrule
Combined & mixed & 2014--24 & 24{,}923 & 2{,}503 & 0.51 \\
\bottomrule
\end{tabular}
\caption{The five sources in the combined dataset. Neutral = share of test sentences labeled neutral.}
\label{tab:sources}
\end{table}

The sources differ most in how often their annotators labeled a sentence neutral, which we call the \emph{neutral rate}. Only 2\% of FiQA's test sentences are neutral, compared with 65\% of TFNS's. Before splitting the data, we remove exact and near-duplicate sentences so that no sentence appears in both the training and test sets. We then split the remaining 24{,}923 sentences into 80\% training, 10\% validation, and 10\% test, keeping the same mix of labels and sources in each part. Every retrieved passage and demonstration comes from the training set, except the six hand-written reasoning examples in the PaLM-CoT prompt. For the experiments in Section~\ref{sec:experiments}, we also build five leave-one-source-out training sets, each of which removes one source from training and retrieval, and smaller training sets of 100 to 10{,}000 sentences, each sampled with three random seeds.

\subsection{Evaluation}
\label{sec:protocol}
\paragraph{Accuracy.}
Our main metric is \fone{}, which computes the F1 score for each class and averages the three, so a method cannot score well by ignoring a small class. We also report accuracy and the Matthews correlation coefficient (MCC), a correlation between predicted and true labels that works well when classes are imbalanced. We train each fine-tuning configuration with three extra random seeds. For every fine-tuned minus prompted gap, we also compute a paired 95\% bootstrap interval over the test sentences with 5{,}000 resamples. Using the saved predictions, we sort each method's errors into two types. A \emph{neutral-cutoff error} mixes up neutral with positive or negative, which means the model misjudged how strong an opinion has to be before a sentence counts as positive or negative. A \emph{polarity flip} mixes up positive and negative.

\paragraph{Cost.}
Prompting adds cost to every query, while fine-tuning has a one-time training cost. If $t_q$ is the average time in seconds to answer one query and $c_{\mathrm{GPU}}$ is the hourly price of the GPU, the cost of one query is
\begin{equation}
c_{\mathrm{query}} = t_q \cdot c_{\mathrm{GPU}} / 3600 .
\label{eq:serve}
\end{equation}
A fine-tuning method also has a one-time training cost $c_{\mathrm{train}}$, equal to its training time in hours multiplied by $c_{\mathrm{GPU}}$. When a prompting method costs more per query, at $c'_{\mathrm{query}}$, the fine-tuned model becomes cheaper overall after
\begin{equation}
N^{\star} = \frac{c_{\mathrm{train}}}{c'_{\mathrm{query}} - c_{\mathrm{query}}}
\label{eq:breakeven}
\end{equation}
queries, a number we call the \emph{break-even volume}. If the prompting method costs less per query, fine-tuning never becomes cheaper. Since every cost is proportional to $c_{\mathrm{GPU}}$, the rankings and break-even volumes do not depend on the GPU price. We use \$1.50 per A100 hour. Per-query time covers the full prediction call, including query embedding and retrieval. One-time setup, such as embedding the retrieval pool or selecting Clustering-ICL's demonstrations, runs before timing and is not counted. Costs cover GPU time only and exclude labeling, which we report as a number of labeled sentences. We also report latency, throughput at batch sizes 1, 8, and 32, and the number of tokens and model calls per query (details in Appendix~\ref{app:impl}).

\section{Experiments}
\label{sec:experiments}
We use Llama-3.1-8B-Instruct as the default base model~\citep{grattafiori2024llama3herdmodels}. To test other base models, we add Qwen2.5-7B-Instruct~\citep{qwen2025qwen25technicalreport} and Mistral-7B-Instruct-v0.3~\citep{jiang2023mistral7b}, and to test model size, we use Llama-3.2-1B-Instruct, Llama-3.2-3B-Instruct, and Llama-3.1-70B-Instruct (with 4-bit weights). We answer four questions (Figure~\ref{fig:overview}b). \textbf{RQ1}: When everything else is held fixed, how do the fourteen configurations compare in accuracy and cost? \textbf{RQ2}: Can a larger model, more prompting, or a different base model replace fine-tuning? \textbf{RQ3}: Where do the two families differ? \textbf{RQ4}: Do the gains from fine-tuning carry over to datasets the model was not trained on? Results for weight precision and batch size are in Appendix~\ref{app:precision}.

\begin{table*}[t]
  \centering
  \renewcommand{\arraystretch}{1.02}
  \setlength{\tabcolsep}{2.6pt}
  \scriptsize
  \begin{tabular*}{\textwidth}{@{\extracolsep{\fill}}l|cc|ccc|ccc|cc|cc@{}}
    \toprule
    \textbf{Method} & \textbf{Family} & \textbf{Output} & \textbf{\fone} & \textbf{Acc} & \textbf{MCC} & \textbf{p50 ms} & \textbf{q/s@1} & \textbf{q/s@32} & \textbf{\$/query} & \textbf{Train \$} & \textbf{Prompt tok} & \textbf{Gen tok} \\
    \midrule
Clustering-ICL & prompt & gen & 0.718 & 0.712 & 0.585 & 63.0 & 13.4 & 23.9 & 3.2e-5 & 0.00 & 379 & 2 \\
Six-part prompt & prompt & gen & 0.651 & 0.649 & 0.497 & 6463.3 & 0.2 & 2.2 & 2.7e-3 & 0.00 & 315 & 250 \\
LLaMA-RAG & prompt & gen & \underline{0.733} & 0.728 & 0.593 & 73.8 & 12.7 & 15.2 & 3.4e-5 & 0.00 & 301 & 1 \\
PaLM-CoT & prompt & gen$\times$8 & 0.714 & 0.711 & 0.552 & 1347.9 & 0.7 & 0.9 & 6.0e-4 & 0.00 & 2825 & 225 \\
HAD & prompt & gen$\times$6 & 0.715 & 0.731 & 0.553 & 13071.9 & 0.1 & 1.1 & 5.3e-3 & 0.00 & 1304 & 502 \\
3-shot logit & prompt & logit & \textbf{0.740} & 0.746 & 0.602 & 27.2 & 36.6 & 53.6 & 1.1e-5 & 0.00 & 141 & 0 \\
\midrule
Instruct-FinGPT & tune & gen & \underline{0.898}$\pm$0.003 & 0.902 & 0.840 & 84.6 & 11.8 & 53.9 & 3.5e-5 & 0.65 & 93 & 1 \\
FinGPT (QLoRA) & tune & gen & 0.892$\pm$0.002 & 0.896 & 0.830 & 127.6 & 7.8 & 50.7 & 5.4e-5 & 0.86 & 93 & 1 \\
I-RAG-RL & tune & gen & \textbf{0.899}$\pm$0.001 & 0.902 & 0.840 & 99.0 & 9.6 & 17.1 & 4.3e-5 & 1.44 & 238 & 1 \\
FinLlama & tune & head & 0.889$\pm$0.003 & 0.894 & 0.827 & 33.9 & 29.4 & 96.0 & 1.4e-5 & 1.88 & 39 & 0 \\
L\&G SFT & tune & logit & 0.889$\pm$0.001 & 0.893 & 0.825 & 54.8 & 17.7 & 62.9 & 2.3e-5 & 1.84 & 40 & 0 \\
L\&G ClassHead & tune & head & 0.892$\pm$0.002 & 0.897 & 0.831 & 54.8 & 18.2 & 69.2 & 2.3e-5 & 1.86 & 39 & 0 \\
BioFinBERT & tune & head & 0.896$\pm$0.003 & 0.902 & 0.840 & 42.3 & 23.7 & 144.7 & 1.8e-5 & 0.49 & 32 & 0 \\
FinBERT-LC & tune & head & 0.894$\pm$0.007 & 0.899 & 0.836 & 43.5 & 22.9 & 146.3 & 1.8e-5 & 0.65 & 32 & 0 \\
    \bottomrule
  \end{tabular*}
  \caption{Accuracy and cost of the fourteen adapted configurations on Llama-3.1-8B-Instruct. Bold and underline mark the best and second-best \fone{} within each family. \fone{}, Acc, and MCC are from seed 42; $\pm$ = standard deviation over three further seeds. gen = generates the label (gen$\times k$: $k$ calls); logit = reads label-word scores; head = classification head; ms = median latency; q/s@$b$ = queries per second at batch size $b$.}
  \label{tab:main}
\end{table*}

\subsection{RQ1: Accuracy and Cost with Everything Else Fixed}
\label{sec:rq1}
Fine-tuning is far more accurate than prompting (Table~\ref{tab:main}). The six prompting configurations score between 0.651 and 0.740 \fone{}, and the eight fine-tuning configurations score between 0.889 and 0.899, so the two groups do not overlap and their averages differ by 0.18. Within fine-tuning, the best and worst configurations are only one point apart, so, as implemented here, the choices that distinguish these methods make little difference. These include the output type, adapter size, training precision, retrieval, and synthetic data. Among the six default prompting configurations, the simplest one is both the most accurate and the cheapest. The three-shot logit baseline reaches 0.740 with a single forward pass, and every method that does more work per query scores lower. The three most expensive, HAD, the six-part prompt, and PaLM-CoT, cost 465, 232, and 53 times as much per query.

Cost depends mostly on how a method produces its label. Classification heads answer 69 to 146 queries per second at batch size 32, while fine-tuned models that generate the label answer 17 to 54, with the same accuracy. At batch size 1, Instruct-FinGPT's \$0.65 training cost is repaid after 123 to 1{,}146 queries against HAD, the six-part prompt, and PaLM-CoT (Equation~\ref{eq:breakeven}), while the other three prompting methods stay cheaper per query but are 0.16 to 0.18 \fone{} less accurate. At batch size 32, the BioFinBERT classification head repays its \$0.49 against every prompting method within about 100{,}000 queries (Appendix~\ref{app:breakeven}). These volumes assume one A100, unmerged LoRA adapters, and GPU time only. Full fine-tuning, which has no separate adapter, is 37\% to 41\% cheaper per query (Appendix~\ref{app:scale}), and Appendix~\ref{app:breakeven} gives ranges under other latency statistics and batch sizes. A higher training cost does not buy accuracy. FinLlama costs \$1.88 to train and reaches 0.889 \fone{}, while BioFinBERT costs \$0.49 and reaches 0.896.

\subsection{RQ2: Can Scale, More Prompting, or a Different Base Model Replace Fine-Tuning?}
\label{sec:rq2}
\begin{figure*}[t]
\centering
\includegraphics[width=\textwidth]{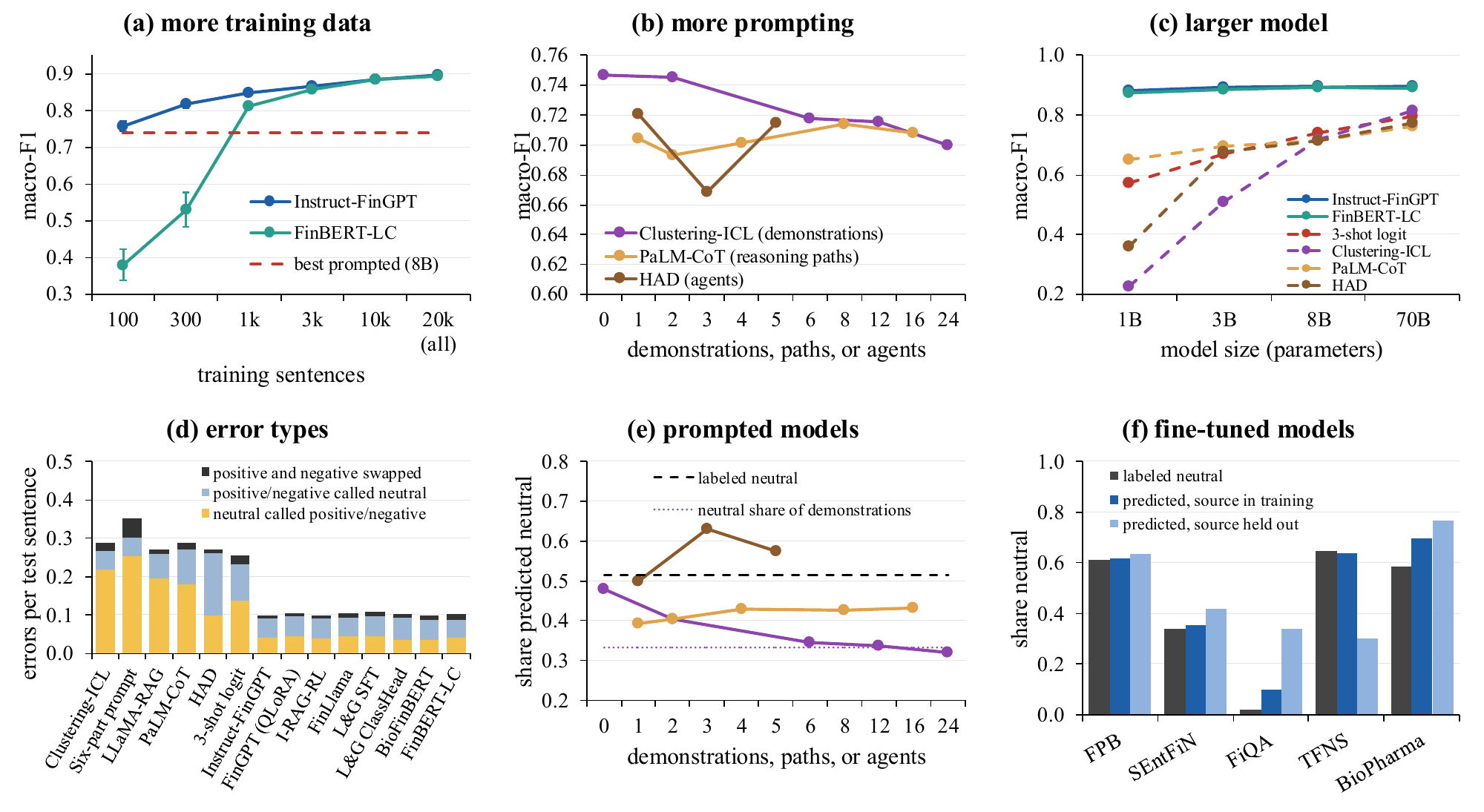}
\caption{(a--c) \fone{} as training data, prompting, and model size increase. (d) Errors per test sentence by type. (e) Share of sentences that prompted models label neutral (colors as in b). (f) Share that fine-tuned models label neutral on each source, with the source in or held out of training.}
\label{fig:results}
\end{figure*}

Fine-tuning beats prompting at every model size we test (Figure~\ref{fig:results}c, Appendix~\ref{app:scale}). From 1B to 70B parameters, prompting improves steadily, from 0.572 to 0.795 \fone{} for the three-shot logit baseline and from 0.227 to 0.814 for Clustering-ICL, while fine-tuning stays between 0.877 and 0.898. The best prompted 70B model is therefore still below every fine-tuned model at every size. The gap also holds on the other base models: fine-tuning beats prompting by 0.18, 0.13, and 0.17 \fone{} on Llama, Qwen, and Mistral (Appendix~\ref{app:backbone}). The base model matters far more for prompting than for fine-tuning. Across the three base models, Clustering-ICL ranges from 0.718 to 0.806 \fone{} and the best prompting method changes (the three-shot logit baseline on Llama and Mistral, Clustering-ICL on Qwen), while Instruct-FinGPT stays between 0.889 and 0.904. Scale is also expensive. The best prompted 70B model costs about 46 times as much per query as the 1B classification head, which is 0.06 \fone{} more accurate.

A small amount of labeled data is enough (Figure~\ref{fig:results}a, Appendix~\ref{app:datasize}). Trained on only 100 sentences, Instruct-FinGPT reaches $0.757 \pm 0.014$ \fone{}, above the best default prompting configuration on the 8B model, and with 300 sentences it reaches $0.817 \pm 0.011$, matching the best prompted 70B model. The classification head needs more data, reaching 0.813 with 1{,}000 sentences and matching the generative adapter at 10{,}000.

More prompting does not help (Figure~\ref{fig:results}b, Appendix~\ref{app:compute}). Clustering-ICL does best with no demonstrations and drops from 0.747 to 0.700 \fone{} as we add up to 24. Sampling 16 reasoning paths instead of one changes accuracy by less than 0.01 while using 16 times as many tokens. The only extra step at query time that helps is retrieval in a model that was also trained with it. I-RAG-RL scores 0.873 without retrieval at test time and 0.897 to 0.899 with it. Equal budgets lead to the same conclusion. When we count training plus $10^3$ to $10^6$ queries, every configuration above 0.75 \fone{} on the accuracy--cost frontier is fine-tuned, and only the two cheapest prompting configurations ever reach the frontier (Appendix~\ref{app:budget}).

\subsection{RQ3: Where Do Prompting and Fine-Tuning Differ?}
\label{sec:rq3}
Most errors confuse neutral with positive or negative (Figure~\ref{fig:results}d, Appendix~\ref{app:errors}). Between 86\% and 97\% of every configuration's errors are of this kind, including those of the best prompted 70B model (95\%) and the smallest fine-tuned 1B model (88\%), and only 3\% to 14\% confuse positive with negative. Prompting methods make 637 to 879 errors on the 2{,}503 test sentences and fine-tuned models make 245 to 268, and nearly all of the difference is in neutral errors. Almost every method can tell positive from negative. The hard part is deciding how strong an opinion must be before a sentence stops being neutral, which we call the \emph{neutral cutoff}. Fine-tuning also removes the bias in the direction of the errors. Five of the six prompting methods call neutral sentences positive or negative far more often than the reverse (54\% to 76\% of their errors, against 15\% to 37\%), while fine-tuned models err in both directions at similar rates (35\% to 42\% and 48\% to 55\%). Fine-tuning raises F1 on every class on all three base models, and the largest change is in neutral recall, which rises from 0.650 to 0.922 on Llama (Appendix~\ref{app:perclass}).

Fine-tuned models predict neutral at about the rate in their training labels, while prompted models follow their prompt. This matches the known tendency of prompted models to favor some labels regardless of the input~\citep{zhao2021calibrateuseimprovingfewshot,fei-etal-2023-mitigating}. Of the test sentences, 51.5\% are labeled neutral, and every fine-tuned configuration predicts neutral for 52\% to 54\% of them. Five of the six prompting methods predict neutral for only 31\% to 47\%, and with Clustering-ICL the share follows the label mix of its demonstrations. This fits work showing that demonstrations mainly convey the label space and answer format~\citep{min-etal-2022-rethinking}. Clustering-ICL uses the same number of demonstrations per label, so with six or more demonstrations one third are neutral, and as we add demonstrations its share of neutral predictions falls from 0.48 toward one third (0.32 with 24), which lowers F1 on the neutral class from 0.761 to 0.673 (Figure~\ref{fig:results}e). HAD moves the other way and predicts neutral for 58\% to 63\% of sentences with three or five agents, likely because its summarizing agent falls back on neutral when the other agents disagree. A larger model does not fix this. With the same prompt, the 70B model makes 19\% to 35\% fewer errors than the 8B model, but 95\% of its remaining errors still involve the neutral label and it still predicts neutral for only 44\% to 45\% of sentences. Prompting methods whose neutral rate is closer to the true one tend to make fewer errors, but matching the rate is not enough. The three-shot logit baseline predicts neutral for 47\% of sentences, close to the true 51.5\%, yet makes 637 errors against 245 for Instruct-FinGPT. Prompted models misjudge which sentences are neutral as well as how many, aligning with previous studies~\citep{wei2025largelanguagemodelsgood}. Correcting the label bias does not close the gap. On Llama and Mistral, class offsets fit on up to 2{,}487 labeled sentences raise the three-shot logit prompt by at most 0.013 \fone{}, while contextual calibration~\citep{zhao2021calibrateuseimprovingfewshot} and demonstrations matched to the training label mix lower it (Appendix~\ref{app:calibration}). The best calibrated prompt stays at least 0.13 below fine-tuning.

\subsection{RQ4: Do Fine-Tuning Gains Carry Over to New Sources?}
\label{sec:rq4}
If fine-tuning gains come from the training data, they should shrink on sources unlike it. We test this by holding out one source at a time. All eight fine-tuning configurations are retrained without it, Clustering-ICL and LLaMA-RAG drop it from their pools, and the four fixed-prompt methods are unchanged (the three-shot logit prompt keeps its FPB demonstrations). The \emph{fine-tuning gain} on a source is the mean \fone{} of the fine-tuned configurations minus that of the prompted ones (Table~\ref{tab:loso}). On the five sources we test, the gain carried over to held-out news but not to the other held-out sources. The two news sources keep most of it, since each still has the other's news in training (FPB from +0.177 to +0.140; SEntFiN from +0.156 to +0.085). TFNS (tweets) falls from +0.238 to $-0.031$ and FiQA (microblog posts) from +0.102 to $-0.030$. BioPharma-Dive, where fine-tuning does not help even in training, falls from $-0.024$ to $-0.062$. Paired 95\% bootstrap intervals put the held-out gain above zero on FPB and SEntFiN, within noise on FiQA, and below zero on TFNS and BioPharma-Dive (Appendix~\ref{app:uncertainty}). FiQA has only two neutral test sentences, but its held-out gain also stays below zero in accuracy ($-0.063$) and in F1 over the positive and negative classes ($-0.019$). Dropping the three-shot logit prompt, the only prompt that keeps FPB text, leaves the FPB gain at +0.141. Removing a source from the demonstration and retrieval pool shifts prompting by $-0.035$ to $+0.086$ \fone{} with no consistent direction (Appendix~\ref{app:persource}), while removing it from training lowers fine-tuned \fone{} by 0.03 to 0.26. In these runs, fine-tuning depended on in-domain examples and prompting barely used them. Training size does not explain the drop. About 10{,}400 sentences remain without TFNS, and 10{,}000 already reach 0.885 \fone{} (Table~\ref{tab:effort}). Removing a source also changes the genre, labeling conventions~\citep{geva-etal-2019-modeling}, and neutral rate~\citep{lipton2018detectingcorrectinglabelshift} of the training data. Because these change together, a source holdout cannot isolate which of them causes the drop, so we report the shift in predicted neutral rate below as an observation.

\begin{table}[t]
\centering
\small
\setlength{\tabcolsep}{3pt}
\begin{tabular}{@{}l|cc|cc|cc@{}}
\toprule
 & \multicolumn{2}{c|}{\textbf{Prompted}} & \multicolumn{2}{c|}{\textbf{Fine-tuned}} & \multicolumn{2}{c}{\textbf{Gain}} \\
\textbf{Source} & in & out & in & out & in & out \\
\midrule
FPB & 0.807 & 0.816 & 0.984 & 0.955 & $+$0.177 & $+$0.140 \\
SEntFiN & 0.751 & 0.753 & 0.907 & 0.837 & $+$0.156 & $+$0.085 \\
FiQA & 0.568 & 0.574 & 0.670 & 0.544 & $+$0.102 & $-$0.030 \\
TFNS & 0.663 & 0.668 & 0.901 & 0.637 & $+$0.238 & $-$0.031 \\
BioPharma & 0.570 & 0.581 & 0.547 & 0.519 & $-$0.024 & $-$0.062 \\
\bottomrule
\end{tabular}
\caption{Average \fone{} of the adapted configurations on each source when it's included in (in) or held out of (out) training and the demonstration and retrieval pools. Gain = fine-tuned minus prompted. Intervals for the out gains are in Table~\ref{tab:loso-ci}.}
\label{tab:loso}
\end{table}

The predicted neutral rate moved toward that of the remaining training data (Figure~\ref{fig:results}f). TFNS is 65\% neutral, but without it the training data is only 39\% neutral, so the models predict neutral for 30\% of TFNS sentences instead of 64\%, and F1 on the neutral class drops from 0.939 to 0.614. FiQA is only 2\% neutral, and without it the models predict neutral for 34\% of FiQA posts instead of 10\%. For FPB, the other news data keeps the predicted share within two points, and its gain holds up.

We find no evidence that dataset age or memorization explains this pattern. If older datasets had leaked into pretraining data~\citep{sainz-etal-2023-nlp}, the held-out gain should fall with age, but the 2014 source keeps the largest gain, the 2018 source keeps none, and the two 2022 sources differ. A direct test with Min-K\% Prob also finds no sign that the base model saw the test sentences during pretraining (Appendix~\ref{app:contam}). BioPharma-Dive is the only source where fine-tuning does worse than prompting even when it is in training. Fine-tuned models predict neutral for 70\% of its sentences against a true rate of 59\%, possibly because about 40\% of its labels came from a language model~\citep{aparicio2024biofinbertfinetuninglargelanguage}. Excluding BioPharma-Dive from the test set leaves the main comparison unchanged. On the other four sources, prompted configurations score 0.658 to 0.746 \fone{} and fine-tuned ones 0.911 to 0.917 (Appendix~\ref{app:perclass}).

\section{Conclusion}
\label{sec:conclusion}
We introduced \ff{}, a benchmark that runs adapted configurations of twelve financial sentiment methods on shared LLM base models under one protocol and reports accuracy alongside inference and training cost. For sentence-level financial sentiment on a shared LLM, its answer to where the compute should go is fine-tuning. In the configurations we tested, fine-tuning beat prompting on all three model families and at every size, and neither a larger model, more prompting, nor calibrating the prompt closed the gap. The gap sits at the neutral class, where prompted models misjudge both how many sentences are neutral and which ones. For practitioners, this gives a simple rule. With labels, a few hundred sentences let a fine-tuned adapter match a much larger prompted model, and with the full training set the cheapest fine-tuning method is as accurate as the most expensive. Without labels, a short prompt with few or no demonstrations does best. Three caveats bound this rule. Gains carried over to held-out news but not to tweets, microblog posts, or biotech news, so a new kind of text should first be checked on a small labeled sample. Which method is cheapest overall depends on query volume and batch size, and our costs cover GPU time on one hardware setup without labeling. Our configurations also adapt each method to a shared model rather than reproduce it in full. Future work can test whether the pattern holds for longer financial documents and other languages.

\section*{Limitations}
\label{sec:limitations}
We study English, sentence-level financial sentiment on five public sources, and longer documents or larger label sets may shift the balance toward prompting. A new language or labeling convention can shift the predicted neutral rate, as held-out sources did (Section~\ref{sec:rq4}), so a small labeled sample is a useful check before deployment. Costs are GPU time on one A100 at \$1.50 per hour, excluding labeling and one-time setup. Rankings do not depend on this price but would change under per-token API pricing. We focus on adapting a shared LLM, so we do not compare against standalone encoder classifiers, and each method is an adapted configuration rather than a full reproduction (Section~\ref{sec:methods}). We release the splits, prompts, deduplication settings, predictions, and timing scripts.

\section*{Ethical Considerations}
\label{sec:ethics}
All five sources are public datasets released for research, and we use them under their original terms. FPB is released under CC BY-NC-SA, so we release the combined dataset under the same license (Appendix~\ref{app:data}). The data are financial news, headlines, and social-media posts about companies and markets. We did not collect new data or annotations, and we did not further anonymize the posts, which may contain public usernames. About 40\% of BioPharma-Dive labels were produced by a language model rather than a person, so scores on that source carry label noise (Section~\ref{sec:data}). Our results compare methods for research purposes. They should not be used as the sole basis for trading or investment decisions, since sentiment labels are one input among many and a model's accuracy on these sources may not hold on new text (Section~\ref{sec:rq4}).

\bibliography{custom}

\appendix
\renewcommand{\topfraction}{0.95}
\renewcommand{\dbltopfraction}{0.95}
\renewcommand{\textfraction}{0.05}
\renewcommand{\floatpagefraction}{0.9}
\renewcommand{\dblfloatpagefraction}{0.9}
\setcounter{topnumber}{4}
\setcounter{dbltopnumber}{3}
\setcounter{totalnumber}{6}
\makeatletter
\setlength{\@fptop}{0pt}\setlength{\@fpsep}{12pt plus 2pt}\setlength{\@fpbot}{0pt plus 1fil}
\setlength{\@dblfptop}{0pt}\setlength{\@dblfpsep}{12pt plus 2pt}\setlength{\@dblfpbot}{0pt plus 1fil}
\makeatother
\setlength{\textfloatsep}{10pt plus 2pt minus 4pt}
\setlength{\dbltextfloatsep}{10pt plus 2pt minus 4pt}
\setlength{\floatsep}{8pt plus 2pt minus 2pt}
\setlength{\dblfloatsep}{8pt plus 2pt minus 2pt}
\setlength{\intextsep}{8pt plus 2pt minus 2pt}

\begin{table*}[!tp]
\centering
\renewcommand{\arraystretch}{1.05}
\setlength{\tabcolsep}{3pt}
\scriptsize
\begin{tabularx}{\textwidth}{@{}>{\hsize=0.55\hsize}Y|>{\hsize=1.55\hsize}Y|>{\hsize=0.75\hsize}Y|>{\hsize=1.15\hsize}Y@{}}
\toprule
\textbf{Configuration} & \textbf{Setup} & \textbf{Adapter} & \textbf{Training} \\
\midrule
Instruct-FinGPT & chat prompt, trained to output the label word (loss on the answer only) & r=16, $\alpha$=32, q/k/v/o & 2 ep, bs 8, lr 1e-4, cosine, warmup 3\% \\
FinGPT (QLoRA) & same as Instruct-FinGPT, with the base model in 4-bit precision & r=16, $\alpha$=32, q/k/v/o & same as Instruct-FinGPT \\
I-RAG-RL & same as Instruct-FinGPT, plus 3 retrieved labeled training examples in the prompt & r=16, $\alpha$=32, q/k/v/o & same, max length 512 \\
FinLlama & classification head on last token, prompt ``Text: \dots Sentiment:'' & r=8, $\alpha$=16, q/v & 5 ep, bs 4$\times$4, lr 2e-4, wd 0.01, best epoch \\
L\&G SFT & plain prompt; label read from the model's scores & r=16, $\alpha$=32, 7 proj. & 3 ep, bs 4$\times$4, lr 2e-4, best epoch \\
L\&G ClassHead & classification head on last token, same prompt & r=16, $\alpha$=32, 7 proj. & 3 ep, bs 4$\times$4, lr 1e-4, best epoch \\
BioFinBERT & classification head on the sentence alone, max length 128 & r=16, $\alpha$=32, q/k/v/o & 2 ep, bs 8, lr 1e-4, best epoch \\
FinBERT-LC & same as BioFinBERT, plus 2{,}000 examples per label, each made by joining two training sentences with the same label & r=16, $\alpha$=32, q/k/v/o & same as BioFinBERT \\
\bottomrule
\end{tabularx}
\caption{Training settings for each fine-tuning configuration. LoRA dropout is 0.05 for all. ep = epochs; bs = batch size; lr = learning rate; wd = weight decay; ``7 proj.'' = the q, k, v, o, gate, up, and down projections; ``best epoch'' = the epoch with the highest validation \fone{} (lowest validation loss for L\&G SFT).}
\label{tab:recipes}
\end{table*}
\begin{table*}[!tp]
\centering
\scriptsize
\setlength{\tabcolsep}{3pt}
\begin{tabular*}{\textwidth}{@{\extracolsep{\fill}}l|cc|cc|cc|cc|cc@{}}
\toprule
 & \multicolumn{2}{c|}{\textbf{FPB}} & \multicolumn{2}{c|}{\textbf{SEntFiN}} & \multicolumn{2}{c|}{\textbf{FiQA}} & \multicolumn{2}{c|}{\textbf{TFNS}} & \multicolumn{2}{c}{\textbf{BioPharma}} \\
\textbf{Method} & in & out & in & out & in & out & in & out & in & out \\
\midrule
Clustering-ICL & 0.820 & 0.906 & 0.758 & 0.764 & 0.591 & 0.623 & 0.655 & 0.645 & 0.596 & 0.587 \\
Six-part prompt & 0.770 & -- & 0.711 & -- & 0.561 & -- & 0.579 & -- & 0.540 & -- \\
LLaMA-RAG & 0.892 & 0.857 & 0.780 & 0.784 & 0.599 & 0.601 & 0.673 & 0.713 & 0.537 & 0.610 \\
PaLM-CoT & 0.861 & -- & 0.721 & -- & 0.626 & -- & 0.674 & -- & 0.578 & -- \\
HAD & 0.675 & -- & 0.733 & -- & 0.509 & -- & 0.716 & -- & 0.553 & -- \\
3-shot logit & 0.824 & -- & 0.803 & -- & 0.524 & -- & 0.681 & -- & 0.618 & -- \\
\midrule
Instruct-FinGPT & 0.983 & 0.971 & 0.905 & 0.840 & 0.674 & 0.557 & 0.909 & 0.679 & 0.589 & 0.538 \\
FinGPT (QLoRA) & 0.983 & 0.967 & 0.904 & 0.841 & 0.671 & 0.530 & 0.902 & 0.682 & 0.519 & 0.524 \\
I-RAG-RL & 0.983 & 0.971 & 0.913 & 0.841 & 0.668 & 0.551 & 0.903 & 0.717 & 0.594 & 0.530 \\
FinLlama & 0.988 & 0.954 & 0.906 & 0.846 & 0.657 & 0.552 & 0.901 & 0.604 & 0.496 & 0.518 \\
L\&G SFT & 0.981 & 0.961 & 0.904 & 0.851 & 0.654 & 0.548 & 0.895 & 0.610 & 0.535 & 0.563 \\
L\&G ClassHead & 0.988 & 0.973 & 0.904 & 0.827 & 0.664 & 0.545 & 0.897 & 0.623 & 0.551 & 0.479 \\
BioFinBERT & 0.983 & 0.911 & 0.909 & 0.817 & 0.684 & 0.538 & 0.897 & 0.604 & 0.565 & 0.524 \\
FinBERT-LC & 0.983 & 0.934 & 0.910 & 0.834 & 0.692 & 0.534 & 0.907 & 0.578 & 0.525 & 0.475 \\
\bottomrule
\end{tabular*}
\caption{\fone{} of each adapted configuration on each source when it is in training (in) or held out (out). -- = fixed prompt, so the score equals the in column.}
\label{tab:persource}
\end{table*}
\section{Method Details}
\label{app:methods}
Every configuration uses the same interface: it takes a sentence and returns a label. All configurations read their settings (base model, adapter, seed, precision, decoding, and data) through the same shared code, and all fine-tuning configurations are trained with the same training code (Table~\ref{tab:recipes}). Configurations that generate text use greedy decoding, except PaLM-CoT, which samples at temperature 0.7 because majority voting needs different answers. The original papers sample at temperature 1 (Clustering-ICL) and 0.5 (PaLM-CoT). Clustering-ICL embeds sentences with the all-mpnet-base-v2 encoder~\citep{reimers-gurevych-2019-sentence} instead of a paid embedding service. LLaMA-RAG and I-RAG-RL retrieve with the same encoder and cosine similarity instead of the word-overlap scores in their original papers, and LLaMA-RAG retrieves from the training set instead of the web. LLaMA-RAG keeps at most five unlabeled passages whose similarity to the query is above 0.50 and skips near-duplicates with similarity above 0.97.

\section{Dataset Construction}
\label{app:data}
We convert each source to the same format and combine them into 25{,}250 sentences. We then remove 267 exact or near-duplicate copies and drop all 60 copies of 24 sentences that appear with different labels in different sources, leaving 24{,}923 sentences. We split these 80/10/10, keeping the mix of labels and sources the same in each split. FiQA labels come from the sign of its sentiment score, SEntFiN keeps only headlines that mention one company, and BioPharma-Dive labels are mapped to the FPB labeling scheme. FPB is released under the CC BY-NC-SA license, so we release the combined dataset under the same license. The combined dataset is 20.3\% negative, 51.5\% neutral, and 28.2\% positive. Each leave-one-source-out split removes one source from training, validation, and the pools that Clustering-ICL and LLaMA-RAG draw from, but keeps the test set the same so the held-out source is scored from the same prediction file as the others. The other four prompts are fixed and do not change; the three examples in the three-shot logit prompt are FPB training sentences, so this prompt still contains FPB text when FPB is held out. The smaller training sets keep the label and source mix of the full training set.

\begin{table*}[!tp]
\centering
\scriptsize
\begin{tabular*}{\textwidth}{@{\extracolsep{\fill}}l|cccc@{}}
\toprule
\textbf{Configuration} & \textbf{Llama-3.2-1B} & \textbf{Llama-3.2-3B} & \textbf{Llama-3.1-8B} & \textbf{Llama-3.1-70B (4-bit)} \\
\midrule
3-shot logit & 0.572 (5.9e-6) & 0.670 (1.0e-5) & 0.740 (1.1e-5) & 0.795 (2.6e-4) \\
Clustering-ICL & 0.227 (2.8e-5) & 0.510 (2.0e-5) & 0.718 (3.2e-5) & 0.814 (4.2e-4) \\
LLaMA-RAG & 0.488 (2.0e-5) & 0.581 (2.6e-5) & 0.733 (3.4e-5) & 0.765 (4.0e-4) \\
PaLM-CoT & 0.650 (2.2e-4) & 0.696 (4.0e-4) & 0.714 (6.0e-4) & 0.763 (6.1e-3) \\
HAD & 0.361 (3.2e-3) & 0.679 (5.3e-3) & 0.715 (5.3e-3) & 0.773 (3.6e-2) \\
\midrule
Instruct-FinGPT, LoRA & 0.884 (1.9e-5) & 0.895 (3.2e-5) & 0.898 (3.5e-5) & 0.898 (4.0e-4) \\
Instruct-FinGPT, full fine-tuning & 0.877 (1.2e-5) & 0.890 (2.0e-5) & -- & -- \\
FinBERT-LC, LoRA head & 0.877 (9.2e-6) & 0.886 (1.6e-5) & 0.894 (1.8e-5) & 0.893 (1.8e-4) \\
FinBERT-LC, full fine-tuning & 0.885 (5.7e-6) & 0.888 (9.6e-6) & 0.897 & -- \\
\bottomrule
\end{tabular*}
\caption{\fone{} (and cost per query in USD) of the adapted configurations for Llama models of different sizes (seed 42). -- = not run. The 8B FinBERT-LC full fine-tuning run used two GPUs, so we report only its \fone{}.}
\label{tab:scale}
\end{table*}
\section{Implementation and Timing}
\label{app:impl}
Every run uses one NVIDIA A100-SXM4 80\,GB GPU (8B full fine-tuning uses two) with PyTorch, 16-bit (bf16) weights, and the Hugging Face Transformers and PEFT libraries~\citep{peft}. For 8-bit and 4-bit weights we use bitsandbytes~\citep{dettmers2022llmint88bitmatrixmultiplication,dettmers2023qloraefficientfinetuningquantized}. We measure latency at batch size 1 on the first 500 test sentences, repeated three times. We skip the first 20 queries of each repetition and wait for the GPU to finish each query before timing the next one. We measure throughput by sending the same 500 sentences through each method at batch sizes 1, 8, and 32. We count prompt tokens, generated tokens, and model calls inside the shared code, so each reasoning path or agent call counts as one call. Training time is logged during training and converted to cost at \$1.50 per GPU hour. When answering queries, we load the LoRA weights on top of the base model without merging them into it. FinGPT is trained and run with a 4-bit base model. All other adapters are trained with 16-bit weights, and in the precision tests we load them unchanged onto the lower-precision base model.

\begin{table*}[!tp]
\centering
\renewcommand{\arraystretch}{1.0}
\setlength{\tabcolsep}{3pt}
\scriptsize
\begin{tabular*}{\textwidth}{@{\extracolsep{\fill}}l|ccc|ccc|ccc@{}}
\toprule
 & \multicolumn{3}{c|}{\textbf{16-bit}} & \multicolumn{3}{c|}{\textbf{8-bit}} & \multicolumn{3}{c}{\textbf{4-bit}} \\
\textbf{Method} & F1 & ms & q/s & F1 & ms & q/s & F1 & ms & q/s \\
\midrule
3-shot logit & 0.740 & 27 & 54 & 0.738 & 144 & 40 & 0.743 & 51 & 52 \\
Clustering-ICL & 0.718 & 63 & 24 & 0.712 & 249 & 7 & 0.680 & 90 & 15 \\
Instruct-FinGPT & 0.898 & 85 & 54 & 0.897 & 282 & 37 & 0.898 & 126 & 51 \\
FinLlama & 0.889 & 34 & 96 & 0.894 & 150 & 69 & 0.887 & 55 & 92 \\
FinBERT-LC & 0.894 & 44 & 146 & 0.896 & 156 & 98 & 0.895 & 65 & 137 \\
\bottomrule
\end{tabular*}
\caption{Weight precision on one A100 80\,GB GPU for the adapted configurations. F1 = \fone; ms = median latency at batch size 1; q/s = queries per second at batch size 32.}
\label{tab:precision}
\end{table*}
\begin{table*}[!tp]
\begin{minipage}[t]{0.485\textwidth}
\centering
\small
\setlength{\tabcolsep}{3pt}
\resizebox{\linewidth}{!}{%
\begin{tabular}{@{}l|cc|cc|c@{}}
\toprule
 & \multicolumn{2}{c|}{\textbf{Instruct-FinGPT}} & \multicolumn{2}{c|}{\textbf{BioFinBERT}} & \\
\textbf{Method} & $b{=}1$ & $b{=}32$ & $b{=}1$ & $b{=}32$ & \textbf{$\Delta$\fone} \\
\midrule
Clustering-ICL & never & 67k & 35k & 34k & $-$0.180 \\
Six-part prompt & 248 & 3.6k & 183 & 2.6k & $-$0.247 \\
LLaMA-RAG & never & 33k & 31k & 20k & $-$0.165 \\
PaLM-CoT & 1{,}146 & 1.4k & 842 & 1.1k & $-$0.184 \\
HAD & 123 & 1.8k & 93 & 1.3k & $-$0.183 \\
3-shot logit & never & 15M & never & 100k & $-$0.158 \\
\bottomrule
\end{tabular}}
\caption{Queries until each fine-tuned configuration's training cost is repaid, at batch size $b$, on one A100 with unmerged LoRA and GPU time only. never = the prompting method is cheaper per query; $\Delta$\fone{} = prompting minus Instruct-FinGPT.}
\label{tab:breakeven}
\end{minipage}\hfill
\begin{minipage}[t]{0.485\textwidth}
\centering
\small
\setlength{\tabcolsep}{2.5pt}
\resizebox{\linewidth}{!}{%
\begin{tabular}{@{}ll|ccccc@{}}
\toprule
 & & \multicolumn{3}{c}{\textbf{$b{=}1$}} & & \\
\textbf{Fine-tuned} & \textbf{Prompting} & p50 & mean & p95 & $b{=}8$ & $b{=}32$ \\
\midrule
BioFinBERT & Clustering-ICL & 57k & 35k & 13k & 31k & 34k \\
BioFinBERT & LLaMA-RAG & 37k & 31k & 18k & 28k & 20k \\
Instruct-FinGPT & Clustering-ICL & never & never & 30k & 62k & 67k \\
Instruct-FinGPT & LLaMA-RAG & never & never & 68k & 52k & 33k \\
\bottomrule
\end{tabular}}
\caption{Break-even volumes for the four closest pairs under different latency statistics (p50 = median, p95 = 95th percentile) and batch sizes $b$.}
\label{tab:breakeven-range}
\end{minipage}
\end{table*}
\section{Break-Even Volumes}
\label{app:breakeven}
Table~\ref{tab:breakeven} gives the number of queries after which the training cost of Instruct-FinGPT and BioFinBERT is repaid against each prompting method, at batch sizes 1 and 32. Training in 4-bit precision (FinGPT) costs more to train and more per query than 16-bit training (Instruct-FinGPT) for slightly lower accuracy. These volumes use mean latency at batch size 1 and throughput at batch size 32. Table~\ref{tab:breakeven-range} recomputes the four closest pairs with median and 95th-percentile latency and with throughput at batch size 8. BioFinBERT breaks even under every setting, after 13k to 57k queries against Clustering-ICL and 18k to 37k against LLaMA-RAG, while Instruct-FinGPT breaks even against them only with batching or under the 95th-percentile latency. All volumes assume one A100, unmerged LoRA adapters, and GPU time only, with labeling and one-time setup excluded (Section~\ref{sec:protocol}).

\begin{table*}[!tp]
\centering
\scriptsize
\begin{tabular*}{\textwidth}{@{\extracolsep{\fill}}l|r|c|cc|c@{}}
\toprule
\textbf{Configuration} & \textbf{Errors} & \textbf{Neutral-cutoff share} & \textbf{neutral$\to$pos./neg.} & \textbf{pos./neg.$\to$neutral} & \textbf{Predicted neutral} \\
\midrule
Clustering-ICL & 720 & 0.93 & 0.76 & 0.17 & 0.35 \\
Six-part prompt & 879 & 0.86 & 0.72 & 0.15 & 0.31 \\
LLaMA-RAG & 680 & 0.96 & 0.71 & 0.24 & 0.39 \\
PaLM-CoT & 723 & 0.94 & 0.62 & 0.31 & 0.43 \\
HAD & 673 & 0.97 & 0.37 & 0.60 & 0.58 \\
3-shot logit & 637 & 0.91 & 0.54 & 0.37 & 0.47 \\
\midrule
Instruct-FinGPT & 245 & 0.91 & 0.42 & 0.49 & 0.52 \\
FinGPT (QLoRA) & 261 & 0.92 & 0.42 & 0.50 & 0.52 \\
I-RAG-RL & 245 & 0.92 & 0.38 & 0.54 & 0.53 \\
FinLlama & 265 & 0.89 & 0.41 & 0.48 & 0.52 \\
L\&G SFT & 268 & 0.91 & 0.41 & 0.50 & 0.52 \\
L\&G ClassHead & 258 & 0.90 & 0.35 & 0.55 & 0.54 \\
BioFinBERT & 245 & 0.89 & 0.37 & 0.53 & 0.53 \\
FinBERT-LC & 252 & 0.88 & 0.40 & 0.48 & 0.52 \\
\midrule
3-shot logit (70B) & 514 & 0.95 & 0.64 & 0.31 & 0.45 \\
Clustering-ICL (70B) & 470 & 0.95 & 0.66 & 0.29 & 0.44 \\
Instruct-FinGPT (1B) & 275 & 0.88 & 0.36 & 0.52 & 0.53 \\
\bottomrule
\end{tabular*}
\caption{Errors of each adapted configuration on the 2{,}503 test sentences (51.5\% labeled neutral). Neutral-cutoff share = fraction of errors that mix up neutral with positive or negative, split by direction in the next two columns; the rest are polarity flips. The last three rows come from the model-size experiments.}
\label{tab:errors}
\end{table*}
\section{Results by Source}
\label{app:persource}
Table~\ref{tab:persource} gives the \fone{} of every configuration on each source, with the source in training and held out of it. All fine-tuned configurations do best on FPB and worst on BioPharma-Dive. Scores on FiQA are low for every method because only two of its test sentences are neutral, so the neutral F1 inside its \fone{} rests on two sentences. FiQA's held-out gain stays below zero under two metrics that do not depend on those two sentences, accuracy ($-0.063$) and F1 over the positive and negative classes ($-0.019$).

\begin{table*}[!tp]
\centering
\footnotesize
\begin{minipage}[t]{0.46\textwidth}
\centering
\setlength{\tabcolsep}{4pt}
\begin{tabular}[t]{@{}r|cc@{}}
\toprule
\textbf{Training sentences} & \textbf{Instruct-FinGPT} & \textbf{FinBERT-LC} \\
\midrule
100 & 0.757$\pm$0.014 & 0.380$\pm$0.041 \\
300 & 0.817$\pm$0.011 & 0.531$\pm$0.047 \\
1{,}000 & 0.849$\pm$0.003 & 0.813$\pm$0.005 \\
3{,}000 & 0.868$\pm$0.003 & 0.858$\pm$0.006 \\
10{,}000 & 0.885$\pm$0.003 & 0.885$\pm$0.003 \\
19{,}933 (all) & 0.898 & 0.894 \\
\bottomrule
\end{tabular}
\vspace{4pt}
\caption{Left: \fone{} for each number of training sentences (mean $\pm$ standard deviation over three random subsets). Right: \fone{} and cost per query for each amount of prompting effort (demos = demonstrations; I-RAG-RL uses the model trained with retrieved examples).}
\label{tab:effort}
\end{minipage}\hfill
\begin{minipage}[t]{0.50\textwidth}
\centering
\setlength{\tabcolsep}{3pt}
\begin{tabular}[t]{@{}l|l|r|c|c@{}}
\toprule
\textbf{Method} & \textbf{Setting} & \textbf{Amount} & \textbf{\fone} & \textbf{\$/query} \\
\midrule
Clustering-ICL & demos & 0 & 0.747 & 2.2e-5 \\
 & & 2 & 0.746 & 7.1e-5 \\
 & & 6 & 0.718 & 3.2e-5 \\
 & & 12 & 0.715 & 6.7e-5 \\
 & & 24 & 0.700 & 7.6e-5 \\
\midrule
PaLM-CoT & paths & 1 & 0.705 & 2.8e-4 \\
 & & 2 & 0.693 & 3.9e-4 \\
 & & 4 & 0.701 & 4.7e-4 \\
 & & 8 & 0.714 & 6.0e-4 \\
 & & 16 & 0.708 & 7.3e-4 \\
\midrule
HAD & agents & 1 & 0.721 & 1.1e-3 \\
 & & 3 & 0.668 & 3.2e-3 \\
 & & 5 & 0.715 & 5.3e-3 \\
\midrule
I-RAG-RL & retrieved & 0 & 0.873 & 3.5e-5 \\
 & & 1 & 0.897 & 4.2e-5 \\
 & & 3 & 0.899 & 4.3e-5 \\
 & & 6 & 0.897 & 4.5e-5 \\
\bottomrule
\end{tabular}
\end{minipage}
\end{table*}
\section{Training Data, Prompting Effort, and Model Size}
\label{app:datasize}
\label{app:compute}
\label{app:scale}
Table~\ref{tab:effort} gives the numbers behind Figure~\ref{fig:results}a and~b: \fone{} for each number of training sentences, and \fone{} and cost per query for each amount of prompting effort and each number of examples I-RAG-RL retrieves at test time. Table~\ref{tab:scale} gives \fone{} and cost per query for each model size. Prompting improves with size, but even the best prompted 70B model (0.814) stays below the smallest fine-tuned model (0.877).

Table~\ref{tab:scale} also compares LoRA with full fine-tuning, which updates all of the model's weights (learning rate $10^{-5}$ instead of $10^{-4}$). Full fine-tuning is within 0.01 \fone{} of LoRA at every size we test, costs about the same to train (\$0.20 to \$0.49, against \$0.25 to \$0.57 for LoRA), and is 37\% to 41\% cheaper per query, because the LoRA weights are kept separate from the base model and add computation to every query.

\begin{table*}[!tp]
\centering
\scriptsize
\setlength{\tabcolsep}{4pt}
\begin{tabular*}{\textwidth}{@{\extracolsep{\fill}}l|ccc|ccc|ccc@{}}
\toprule
 & \multicolumn{3}{c|}{\textbf{Negative}} & \multicolumn{3}{c|}{\textbf{Neutral}} & \multicolumn{3}{c}{\textbf{Positive}} \\
\textbf{Configuration} & P & R & F1 & P & R & F1 & P & R & F1 \\
\midrule
Clustering-ICL & 0.618 & 0.951 & 0.749 & 0.856 & 0.575 & 0.688 & 0.654 & 0.790 & 0.715 \\
Six-part prompt & 0.556 & 0.822 & 0.663 & 0.836 & 0.511 & 0.634 & 0.569 & 0.776 & 0.656 \\
LLaMA-RAG & 0.681 & 0.847 & 0.755 & 0.830 & 0.623 & 0.712 & 0.652 & 0.835 & 0.733 \\
PaLM-CoT & 0.704 & 0.782 & 0.741 & 0.787 & 0.651 & 0.712 & 0.623 & 0.770 & 0.689 \\
HAD & 0.719 & 0.622 & 0.667 & 0.720 & 0.805 & 0.760 & 0.767 & 0.675 & 0.718 \\
3-shot logit & 0.639 & 0.910 & 0.751 & 0.799 & 0.734 & 0.765 & 0.769 & 0.648 & 0.704 \\
\midrule
Instruct-FinGPT & 0.899 & 0.888 & 0.893 & 0.907 & 0.921 & 0.914 & 0.895 & 0.878 & 0.886 \\
FinGPT (QLoRA) & 0.904 & 0.884 & 0.894 & 0.901 & 0.915 & 0.908 & 0.881 & 0.870 & 0.875 \\
I-RAG-RL & 0.910 & 0.896 & 0.903 & 0.901 & 0.928 & 0.914 & 0.899 & 0.860 & 0.879 \\
FinLlama & 0.891 & 0.884 & 0.888 & 0.903 & 0.915 & 0.909 & 0.879 & 0.862 & 0.870 \\
L\&G SFT & 0.913 & 0.869 & 0.890 & 0.898 & 0.915 & 0.906 & 0.870 & 0.871 & 0.870 \\
L\&G ClassHead & 0.911 & 0.882 & 0.896 & 0.893 & 0.930 & 0.911 & 0.894 & 0.847 & 0.870 \\
BioFinBERT & 0.914 & 0.853 & 0.882 & 0.903 & 0.930 & 0.916 & 0.893 & 0.887 & 0.890 \\
FinBERT-LC & 0.914 & 0.873 & 0.893 & 0.907 & 0.922 & 0.914 & 0.874 & 0.878 & 0.876 \\
\bottomrule
\end{tabular*}
\caption{Per-class precision (P), recall (R), and F1 of each adapted configuration on Llama-3.1-8B-Instruct (seed 42, 2{,}503 test sentences).}
\label{tab:perclass-config}
\end{table*}
\begin{table*}[!tp]
\begin{minipage}[t]{0.485\textwidth}
\centering
\footnotesize
\setlength{\tabcolsep}{4pt}
\begin{tabular}{@{}l|ccc@{}}
\toprule
\textbf{Method} & \textbf{Llama} & \textbf{Qwen} & \textbf{Mistral} \\
\midrule
Clustering-ICL & 0.718 & \textbf{0.806} & \underline{0.770} \\
Six-part prompt & 0.651 & 0.697 & 0.656 \\
LLaMA-RAG & \underline{0.733} & 0.750 & 0.735 \\
PaLM-CoT & 0.714 & \underline{0.751} & 0.704 \\
HAD & 0.715 & 0.750 & 0.702 \\
3-shot logit & \textbf{0.740} & 0.724 & \textbf{0.772} \\
\midrule
Instruct-FinGPT & \underline{0.898} & 0.889 & \textbf{0.904} \\
FinGPT (QLoRA) & 0.892 & \underline{0.893} & 0.899 \\
I-RAG-RL & \textbf{0.899} & \textbf{0.894} & \underline{0.903} \\
FinLlama & 0.889 & 0.796 & 0.886 \\
L\&G SFT & 0.889 & 0.886 & 0.869 \\
L\&G ClassHead & 0.892 & 0.890 & 0.890 \\
BioFinBERT & 0.896 & 0.888 & 0.894 \\
FinBERT-LC & 0.894 & 0.881 & 0.897 \\
\midrule
Mean, prompting & 0.712 & 0.746 & 0.723 \\
Mean, fine-tuning & 0.894 & 0.877 & 0.893 \\
Gap & $+$0.182 & $+$0.131 & $+$0.170 \\
\bottomrule
\end{tabular}
\caption{\fone{} of the adapted configurations on Llama-3.1-8B, Qwen2.5-7B, and Mistral-7B (seed 42). Bold and underline mark the best and second-best score within each family.}
\label{tab:backbone}
\end{minipage}\hfill
\begin{minipage}[t]{0.485\textwidth}
\centering
\small
\setlength{\tabcolsep}{3pt}
\begin{tabular}{@{}l|r|cc@{}}
\toprule
\textbf{Configuration} & \textbf{Labels} & \textbf{Llama} & \textbf{Mistral} \\
\midrule
3-shot logit prompt & 0 & 0.740 & 0.774 \\
\quad + contextual calibration & 0 & 0.653 & 0.712 \\
\quad + class offsets & 100 & 0.737 & 0.769 \\
\quad + class offsets & 300 & 0.743 & 0.765 \\
\quad + class offsets & 2{,}487 & 0.753 & 0.770 \\
Label-matched demos & 0 & 0.722 & 0.740 \\
\quad + class offsets & 2{,}487 & 0.733 & 0.752 \\
\midrule
Instruct-FinGPT & 19{,}933 & 0.898 & 0.904 \\
\bottomrule
\end{tabular}
\caption{\fone{} of the three-shot logit prompt with label-bias corrections, against fine-tuning. Labels = labeled sentences used for calibration or training.}
\label{tab:calibration}
\vspace{2pt}
\centering
\footnotesize
\setlength{\tabcolsep}{2.5pt}
\resizebox{\linewidth}{!}{%
\begin{tabular}{@{}l|r|ccc|c@{}}
\toprule
\textbf{Held-out source} & \textbf{Test} & \textbf{Prompted} & \textbf{Fine-tuned} & \textbf{Gain} & \textbf{95\% interval} \\
\midrule
FPB & 228 & 0.816 & 0.955 & $+$0.140 & [$+$0.107, $+$0.176] \\
FPB, no 3-shot & 228 & 0.814 & 0.955 & $+$0.141 & [$+$0.108, $+$0.178] \\
SEntFiN & 786 & 0.753 & 0.837 & $+$0.085 & [$+$0.063, $+$0.107] \\
FiQA & 114 & 0.574 & 0.544 & $-$0.030 & [$-$0.074, $+$0.016] \\
TFNS & 1{,}191 & 0.668 & 0.637 & $-$0.031 & [$-$0.049, $-$0.013] \\
BioPharma & 184 & 0.581 & 0.519 & $-$0.062 & [$-$0.119, $-$0.005] \\
\bottomrule
\end{tabular}}
\caption{Held-out fine-tuning gain per source with paired 95\% bootstrap intervals (mean \fone{} over the adapted configurations).}
\label{tab:loso-ci}
\end{minipage}
\end{table*}
\section{Other Base Models}
\label{app:backbone}
Table~\ref{tab:backbone} repeats all fourteen configurations on three base models. Fine-tuning beats prompting by 0.13 to 0.18 \fone{} on every base model. On the same base model, every fine-tuned configuration beats every prompting configuration, except FinLlama on Qwen (0.796, from a single seed), which Clustering-ICL beats (0.806).

\section{Weight Precision and Batch Size}
\label{app:precision}
\paragraph{Lower precision saves memory but not time on this GPU.}
When we load the same adapters onto 8-bit and 4-bit versions of the base model~\citep{dettmers2022llmint88bitmatrixmultiplication,dettmers2023qloraefficientfinetuningquantized}, fine-tuned accuracy stays within 0.006 \fone{} of 16-bit (Table~\ref{tab:precision}). However, for fine-tuned models, latency per query rises from 34--85\,ms to 55--126\,ms with 4-bit weights and to 150--282\,ms with 8-bit weights, and throughput at batch size 32 drops by 4\% to 33\%. Clustering-ICL loses 0.038 \fone{} with 4-bit weights, while the three-shot logit baseline does not change. If the 16-bit model fits in GPU memory, lowering precision does not reduce cost.

\paragraph{Batching does not close the gap between the families.}
Going from batch size 1 to 32 increases throughput 3.3 to 6.4 times for classification heads, 1.8 to 6.5 times for generative adapters, and 1.4 to 14 times for the three prompting methods that generate long outputs, which start from much lower throughput (Table~\ref{tab:main}). Even at batch size 32, HAD answers 1.1 queries per second while FinBERT-LC answers 146, so no batch size brings a prompting method close to a fine-tuned classification head.

\section{Calibrated Prompting}
\label{app:calibration}
Table~\ref{tab:calibration} tests whether correcting the label bias of a prompted model closes the gap to fine-tuning. We use the three-shot logit prompt, the best default prompting configuration on Llama and Mistral, and apply three corrections. Contextual calibration divides out the label scores the model gives to a content-free input~\citep{zhao2021calibrateuseimprovingfewshot}. Class offsets add one score per class, fit to maximize \fone{} on 100, 300, or 2{,}487 labeled sentences. Label-matched demonstrations replace the three examples with six whose labels follow the training label mix (one negative, three neutral, two positive). Rows with 100 or 300 labels and the label-matched rows average three random draws. Class offsets change \fone{} by at most 0.013, contextual calibration and label-matched demonstrations lower it, and the best variant stays at least 0.13 below fine-tuning on both models. Contextual calibration hurts because both models score the content-free input as strongly neutral.

\section{Uncertainty}
\label{app:uncertainty}
We compute paired 95\% bootstrap intervals over test sentences with 5{,}000 resamples. Across the three base models, 143 of the 144 fine-tuned minus prompted \fone{} gaps have intervals above zero. The exception is FinLlama on Qwen, the single-seed case in Appendix~\ref{app:backbone}. Table~\ref{tab:loso-ci} gives the intervals for the held-out gains in Table~\ref{tab:loso}. The second FPB row drops the three-shot logit prompt, the only prompt that keeps FPB text when FPB is held out.

\section{Per-Class Scores}
\label{app:perclass}
Table~\ref{tab:perclass} gives F1 for each class, averaged over the six prompting and the eight fine-tuned configurations on each base model. Fine-tuning raises F1 on every class, and the largest change is in neutral recall. Excluding BioPharma-Dive from the test set leaves the comparison unchanged. On the other four sources, prompted configurations score 0.658 to 0.746 \fone{} and fine-tuned configurations 0.911 to 0.917.
Table~\ref{tab:perclass-config} gives per-class precision, recall, and F1 for each of the fourteen adapted configurations on Llama-3.1-8B (seed 42). Five of the six prompting configurations miss many neutral sentences, with neutral recall from 0.51 to 0.73, and over-predict the negative class, with negative recall from 0.78 to 0.95 but negative precision from 0.56 to 0.70. HAD is the exception among prompting configurations, with neutral recall of 0.81 and negative recall of 0.62. Every fine-tuned configuration keeps precision and recall between 0.85 and 0.93 on all three classes.

\begin{table}[!htbp]
\centering
\small
\setlength{\tabcolsep}{2.5pt}
\resizebox{\columnwidth}{!}{%
\begin{tabular}{@{}l|ccc@{}}
\toprule
 & \textbf{Llama} & \textbf{Qwen} & \textbf{Mistral} \\
\midrule
Negative F1 & 0.721 $\to$ 0.893 & 0.765 $\to$ 0.875 & 0.759 $\to$ 0.891 \\
Neutral F1 & 0.712 $\to$ 0.912 & 0.747 $\to$ 0.902 & 0.693 $\to$ 0.913 \\
Positive F1 & 0.702 $\to$ 0.877 & 0.727 $\to$ 0.854 & 0.718 $\to$ 0.874 \\
Neutral recall & 0.650 $\to$ 0.922 & 0.693 $\to$ 0.924 & 0.600 $\to$ 0.928 \\
\bottomrule
\end{tabular}}
\caption{Per-class scores, prompted mean $\to$ fine-tuned mean, on three base models.}
\label{tab:perclass}
\end{table}
\section{Equal-Budget Comparison}
\label{app:budget}
Table~\ref{tab:budget} places every configuration in Tables~\ref{tab:main} and~\ref{tab:effort} at its total GPU cost, training plus $N$ queries at batch size 1, and lists the configurations on the accuracy--cost frontier. A configuration is on the frontier when no cheaper one is more accurate. Only the three-shot logit prompt and zero-shot Clustering-ICL reach it, and above 0.75 \fone{} every frontier point is fine-tuned at every budget.

\begin{table}[!htbp]
\centering
\small
\setlength{\tabcolsep}{2.5pt}
\resizebox{\columnwidth}{!}{%
\begin{tabular}{@{}r|cc|cccc@{}}
\toprule
 & \textbf{3-shot} & \textbf{Clust.-ICL} & \textbf{FinLlama} & \textbf{BioFin-} & \textbf{Instruct-} & \textbf{I-RAG-RL} \\
 & \textbf{logit} & \textbf{0 demos} & & \textbf{BERT} & \textbf{FinGPT} & \\
\midrule
\fone{} & 0.740 & 0.747 & 0.889 & 0.896 & 0.898 & 0.899 \\
\midrule
\textbf{$N$} & \multicolumn{6}{c}{Total cost in USD} \\
$10^3$ & 0.01 & 0.02 & -- & 0.51 & 0.69 & 1.48 \\
$10^4$ & 0.11 & 0.22 & -- & 0.67 & 1.00 & 1.87 \\
$10^5$ & 1.10 & 2.20 & -- & 2.29 & 4.15 & 5.74 \\
$10^6$ & 11.0 & -- & 15.9 & 18.5 & 35.7 & 44.4 \\
\bottomrule
\end{tabular}}
\caption{Configurations on the accuracy--cost frontier at each query volume $N$ (Llama-3.1-8B, batch size 1): total cost in USD, with each configuration's \fone{} under its name. -- = not on the frontier at that volume.}
\label{tab:budget}
\end{table}
\section{Error Types}
\label{app:errors}
Table~\ref{tab:errors} breaks down each configuration's errors by type and direction.

\section{Contamination Check}
\label{app:contam}
To test whether the base model saw the test sentences during pretraining, we score each sentence with Min-K\% Prob~\citep{shi2024detectingpretrainingdatalarge}. This score is the average log-probability that the model gives to the 20\% of tokens in the sentence that it finds least likely. Text the model saw during pretraining usually has no very unlikely tokens, so a higher score suggests the model may have seen it. As a comparison, we ask Qwen2.5-7B-Instruct to paraphrase each sentence and score both the original and the paraphrase with Llama-3.1-8B-Instruct. If the model had memorized the originals, it would score them higher than their paraphrases, and the area under the ROC curve (AUROC) for telling them apart would be well above 0.5, the value expected when the two cannot be told apart.

\begin{table}[!htbp]
\centering
\small
\setlength{\tabcolsep}{3pt}
\begin{tabular}{@{}lrccc@{}}
\toprule
\textbf{Source} & \textbf{Sentences} & \textbf{Original} & \textbf{Paraphrase} & \textbf{AUROC} \\
\midrule
FPB & 228 & $-8.43$ & $-8.30$ & 0.48 \\
SEntFiN & 786 & $-9.14$ & $-9.18$ & 0.52 \\
FiQA & 114 & $-10.04$ & $-9.93$ & 0.47 \\
TFNS & 1{,}191 & $-9.08$ & $-9.45$ & 0.58 \\
BioPharma & 184 & $-9.09$ & $-8.85$ & 0.45 \\
\midrule
All & 2{,}503 & $-9.08$ & $-9.24$ & 0.54 \\
\bottomrule
\end{tabular}
\caption{Mean Min-K\% Prob score of the original test sentences and their paraphrases, and the AUROC for telling them apart (0.5 = no difference).}
\label{tab:contam}
\end{table}
Table~\ref{tab:contam} shows no such pattern. The AUROC is 0.45 to 0.52 on four of the five sources, and on three of them the originals score slightly lower than their paraphrases. FPB, the oldest source and the one that keeps the largest fine-tuning gain when held out, has an AUROC of 0.48. Only TFNS is above 0.55 (0.58), but TFNS is also the source whose fine-tuning gain disappears when it is held out, so memorization cannot explain those results. The score is also barely related to whether a prompting method labels a sentence correctly. Across the six prompting methods and five sources, every point-biserial correlation is between $-0.22$ and $0.10$, and only one of the 30 is significant after a Bonferroni correction. Min-K\% Prob can suggest but not prove that a model saw a text, so this test cannot rule out pretraining exposure, but it gives no sign that exposure explains our results.

\end{document}